\documentclass[sigconf]{acmart}
\AtBeginDocument{%
  }

\setcopyright{none}
\renewcommand\footnotetextcopyrightpermission[1]{}

\begin{document}

\title{Recursive Label-Driven Retrieval for Multi-Hop Question Answering}

\author{Sara Mazaheri}
\email{smazaheri@brocku.ca}
\correspondingauthor
\affiliation{%
  \institution{Brock University}
  \city{St. Catharines}
  \state{Ontario}
  \country{Canada}
}

\author{Ali Dadashzadeh}
\email{adadashzadeh@brocku.ca}
\affiliation{%
  \institution{Brock University}
  \city{St. Catharines}
  \state{Ontario}
  \country{Canada}
}

\author{Arash Niroomand Alankesh}
\email{aniroomand@brocku.ca}
\affiliation{%
  \institution{University of Guilan}
  \city{Rasht}
  \state{Guilan}
  \country{Iran}
}

\author{Renata Dividino}
\email{rdividino@brocku.ca}
\affiliation{%
  \institution{Brock University}
  \city{St. Catharines}
  \state{Ontario}
  \country{Canada}
}

\renewcommand{\shortauthors}{Mazaheri et al.}

\begin{abstract}
  Multi-hop question answering requires retrieving and combining evidence that is distributed across multiple documents. Retrieval-augmented generation (RAG) can ground large language models (LLMs) in external evidence, but standard retrieval primarily ranks passages by semantic or lexical similarity to the original query. This can miss intermediate evidence whose relevance becomes apparent only after earlier retrieval steps. We propose \textsc{Reglar} (Recursive Label-Driven Retrieval), a retrieval framework that progressively expands the retrieval space using entities extracted from the query and previously retrieved documents. Given a query, \textsc{Reglar} first extracts query-relevant entities and retrieves documents whose labels match these entities. It then re-extracts entities from the retrieved evidence and uses the expanded entity set to guide subsequent retrieval rounds. We evaluate fixed recursion depths and a convergent variant that continues until no new labels are identified, allowing us to study the effect of recursive expansion on multi-hop evidence discovery. Experiments on 2WikiMultiHopQA, HotpotQA, and MuSiQue using GPT-4.1-mini show that recursive label-driven retrieval improves answer quality over non-recursive label retrieval, with the largest gains occurring from the initial recursive expansion. The convergent variant reaches 72.60\% EM and 78.50\% F1 on 2WikiMultiHopQA, while deeper fixed-depth expansion produces smaller and non-monotonic changes. Additional evaluation with Qwen3-8B as the reader shows that the gain from recursive expansion is not limited to a single reader model. The code, prompts, and implementation details are publicly available at \url{https://github.com/mehrshaad/REGLAR}.
\end{abstract}

\keywords{Retrieval-Augmented Generation, Recursive Retrieval, Label-Driven Retrieval, Multi-hop Question Answering, Large Language Models}

\maketitle
\thispagestyle{plain}
\pagestyle{plain}

\section{Introduction}

Large language models (LLMs) perform well across a wide range of language tasks, but they are limited to the knowledge present in their training data and remain prone to hallucination on questions that require several reasoning steps~\cite{10.1145/3703155}. Retrieval-augmented generation (RAG)~\cite{lewis2020retrieval,asaiself,jiang-etal-2023-active,yu2023augmentation,ram2023context} mitigates this by grounding generation in externally retrieved evidence. Standard RAG typically represents documents as passages, retrieves the top-$k$ passages using lexical~\cite{10.1561/1500000019} or dense~\cite{karpukhin-etal-2020-dense} similarity, and provides them to an LLM for answer generation. While effective when relevant evidence is directly aligned with the query, this retrieval strategy can fail on multi-hop question answering, where the answer depends on evidence distributed across multiple documents~\cite{xiong2021answering,trivedi-etal-2023-interleaving}. In such cases, intermediate evidence may have limited similarity to the original query and therefore remain unretrieved, even when it is essential for completing the reasoning chain.

Consider the question: \textit{``Where was the place of death of the director of film Dixon's Return?''} The first step is to identify the film's director; the second requires retrieving the director's biographical information to obtain the place of death. The biography may not be strongly related to the original query, but the intermediate entity discovered in the first step provides a new retrieval signal. This illustrates a fundamental limitation of single-stage retrieval: relevant information discovered during retrieval is not used to guide subsequent retrieval.

Several approaches address multi-hop retrieval through iterative reasoning and retrieval. IRCoT~\cite{trivedi-etal-2023-interleaving} interleaves chain-of-thought reasoning with retrieval, while MDR~\cite{xiong2021answering} performs iterative dense retrieval using information from previously retrieved documents. Other graph-based and graph-augmented methods exploit document or knowledge-graph structure to improve evidence discovery~\cite{asai2020learning,liu2024explore,liang2024empowering,wang2024knowledge,sunthink,luoreasoning,he2024g,sen-etal-2023-knowledge,li2024graph,guo2024lightrag,liu-etal-2025-hoprag,gutierrez2024hipporag}. These methods demonstrate the value of going beyond direct query--passage similarity, but they may require explicit graph construction, entity linking, or additional reasoning components.

We propose \textsc{REGLAR} (Recursive Label-Driven Retrieval), a retrieval framework that uses entities extracted from the query and previously retrieved evidence to progressively expand the retrieval space. Given a query, \textsc{REGLAR} first extracts query entities and retrieves documents whose labels or titles match those entities. Entities are then re-extracted from the retrieved documents and added to the retrieval set, enabling subsequent retrieval rounds to target intermediate evidence that is not explicitly mentioned in the original query. The expanded entity set is finally used to retrieve and rank passages for answer generation. The framework supports both fixed-depth recursion and a convergent setting that continues expansion until no new entities are identified, allowing us to study how retrieval depth affects multi-hop question answering. Experiments on 2WikiMultiHopQA, HotpotQA, and MuSiQue show that recursive entity expansion substantially improves answer quality over non-recursive label-based retrieval, with the largest gains occurring at the first recursive step.

Our contributions are as follows. First, we formulate multi-hop retrieval as recursive expansion of an entity set, in which entities found in retrieved evidence become retrieval signals for the next round; this requires no document graph, knowledge graph, or trained retriever, only an index of document labels. Second, we propose \textsc{REGLAR}, a training-free framework that implements this expansion with fixed-depth and convergent stopping. Third, we evaluate \textsc{REGLAR} on 2WikiMultiHopQA, HotpotQA, and MuSiQue against lexical, dense, iterative, and hyperlink-based retrieval, showing that recursive expansion substantially improves answer quality and supporting-document recall over non-recursive label retrieval, that most of the benefit comes from the first expansion, and that deeper expansion increases cost without proportional gains.

\section{Related Work}

Multi-hop question answering has motivated retrieval methods that move beyond single-stage similarity search. Iterative approaches such as MDR~\cite{xiong2021answering} condition subsequent retrieval on previously retrieved passages, while IRCoT~\cite{trivedi-etal-2023-interleaving} interleaves retrieval with intermediate chain-of-thought reasoning. Baleen~\cite{khattab2021baleen} progressively condenses retrieved evidence to guide later retrieval, and FLARE~\cite{jiang-etal-2023-active} triggers retrieval during generation based on model uncertainty. More recent approaches further incorporate structured reasoning, including reasoning-tree-guided retrieval~\cite{shi2026reasoning}, hierarchical sentence graphs~\cite{liang2026sentgraph}, and semantic path-based traversal~\cite{fu2026s}. These methods demonstrate the value of iterative evidence acquisition, but generally rely on explicit reasoning, query reformulation, or additional graph structures.

Graph-based retrieval provides another direction for improving multi-hop evidence discovery. Asai et al.~\cite{asai2020learning} exploit the Wikipedia hyperlink graph to follow document-level reasoning paths, while WebRAG~\cite{mazaheri2025enhancing} uses hyperlink-based document expansion to retrieve evidence beyond direct semantic similarity. Other methods construct auxiliary passage graphs or knowledge graphs to support retrieval and reasoning, including RAPTOR~\cite{sarthi2024raptor}, GraphRAG~\cite{edge2024local}, GNN-RAG~\cite{mavromatis2024gnn}, G-Retriever~\cite{he2024g}, HippoRAG~\cite{gutierrez2024hipporag}, KG2RAG~\cite{zhu2025knowledge}, and HopRAG~\cite{liu-etal-2025-hoprag}. Knowledge-graph-oriented methods such as RoG~\cite{luoreasoning}, PoG~\cite{tan2024paths}, Think-on-Graph~\cite{sunthink}, and KELDaR~\cite{li-etal-2024-framework} similarly use structured entities, relations, or reasoning paths to improve evidence aggregation. However, many of these approaches require explicit graph construction, entity linking, GNN-based processing, or specialized reasoning pipelines.

\textsc{REGLAR} differs by using retrieved evidence itself to expand the retrieval space. Rather than constructing or traversing an auxiliary knowledge graph, it extracts entities from the query and previously retrieved documents and uses these labels to perform subsequent retrieval rounds. This recursive formulation allows intermediate entities discovered during retrieval to become new retrieval signals, extending evidence discovery beyond what is directly identifiable from the original query. The approach therefore complements iterative reasoning and graph-based retrieval with a lightweight, training-free mechanism for progressive evidence expansion.

\section{Methodology}

\begin{figure*}[t!]
  \centering
  \includegraphics[width=\linewidth]{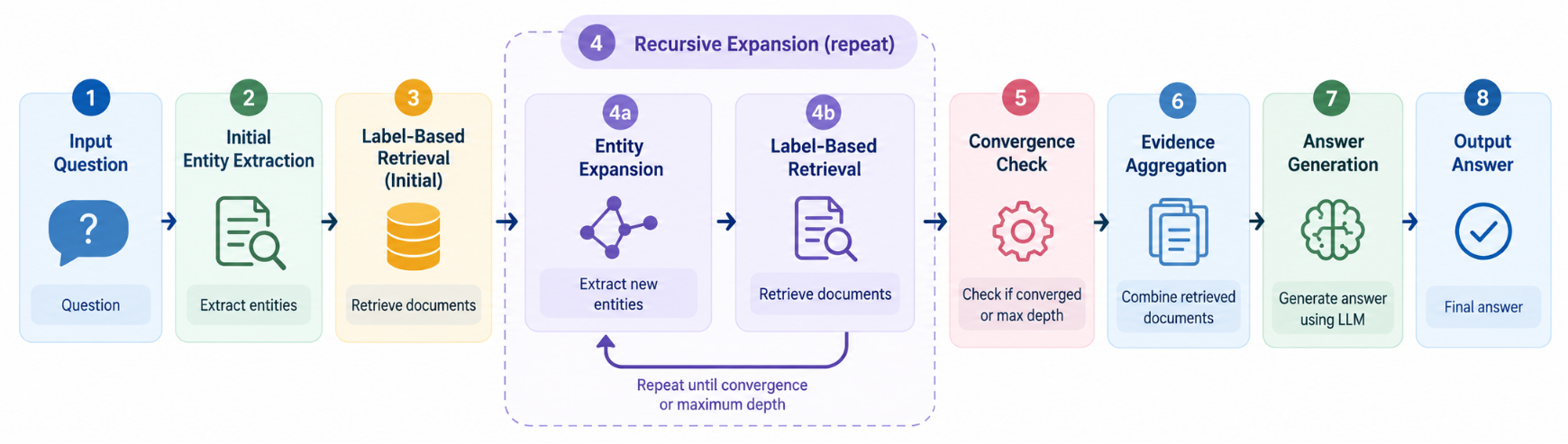}
  \caption{\textsc{REGLAR} applied to a multi-hop nationality comparison query
  from 2WikiMultiHopQA~\cite{ho-etal-2020-constructing}. Query entities are first
  used to retrieve their corresponding document labels. Entities extracted from
  the retrieved evidence are then used to retrieve additional documents,
  enabling the system to follow the reasoning chain from the queried films to
  their directors and then to the required nationality information.}
  \Description{Pipeline diagram: query entities retrieve labeled documents, entities extracted from those documents retrieve further documents, and the final entity set selects passages for the reader.}
  \label{fig:pipeline}
\end{figure*}

\textsc{REGLAR} (Recursive Label-Driven Retrieval) progressively expands the
retrieval space using entities discovered during retrieval. Rather than relying
only on the entities explicitly expressed in the query, \textsc{REGLAR} uses
entities extracted from previously retrieved documents as new retrieval signals.
The framework therefore allows intermediate information discovered at one
stage to guide subsequent retrieval rounds. Figure~\ref{fig:pipeline} illustrates
the overall process.

\subsection{Problem Formulation}

Let $\mathcal{D}=\{d_1,d_2,\ldots,d_N\}$ denote a document collection, where
each document $d_i$ has a title $t_i$ and textual content. Each document is
partitioned into passages, giving the passage collection
\[
\mathcal{C}=\bigcup_{i=1}^{N}\mathrm{chunk}(d_i).
\]
Given a query $q$, the goal is to retrieve a set of passages
$\mathcal{C}^{**}\subseteq\mathcal{C}$ that provides relevant evidence for
multi-hop question answering:
\[
\mathcal{R}(q,\mathcal{D})\rightarrow\mathcal{C}^{**},
\qquad
k_{\min}\leq|\mathcal{C}^{**}|\leq k_{\max}.
\]

Unlike standard RAG, which uses the original query as the primary retrieval
signal, \textsc{REGLAR} expands the retrieval signals using entities extracted
from previously retrieved evidence. Let $E^{(0)}=\varepsilon(q)$ denote the
initial set of entities extracted from the query. At recursion round $r$,
documents associated with the current entity set are retrieved using a label
matching function:
\[
\mathcal{D}_{\mathrm{matched}}^{(r)}
=
R_{\mathrm{label}}\!\left(E^{(r-1)},\mathcal{D}\right).
\]
New entities are then extracted from the retrieved documents and used to expand
the entity set:
\[
E_{\mathrm{new}}^{(r)}
=
\varepsilon\!\left(\mathcal{D}_{\mathrm{matched}}^{(r)}\right).
\]

\subsection{Entity Extraction and Label-Based Retrieval}

The initial entity set is extracted from the query as
\[
E^{(0)}=\varepsilon(q).
\]
Each entity is matched against cached document labels or titles. The implemented
matching procedure supports exact and partial matching, normalization of
formatting differences such as spaces and underscores, and a guarded
reverse-containment rule for cases where an extracted entity is more specific
than a stored document title. The initial matched document set is therefore
\[
\mathcal{D}_{\mathrm{matched}}^{(0)}
=
\left\{
d_i\in\mathcal{D}
\mid
\exists e\in E^{(0)}:
\mu(e,t_i)=1
\right\},
\]
where $\mu$ denotes the label-matching function.

These documents provide the initial evidence and the source of entities used
for recursive expansion. The non-recursive Labeled RAG configuration corresponds
to $d=0$, where the initial label-matched documents are used directly for final
passage retrieval.

\subsection{Recursive Entity Expansion}

At recursion round $r$, \textsc{REGLAR} retrieves documents associated with the
current entity set:
\[
\mathcal{D}_{\mathrm{matched}}^{(r)}
=
R_{\mathrm{label}}\!\left(E^{(r-1)},\mathcal{D}\right).
\]
The retrieved content is then passed to the entity extraction component:
\[
E_{\mathrm{new}}^{(r)}
=
\varepsilon\!\left(
\mathcal{D}_{\mathrm{matched}}^{(r)}
\right).
\]
From these candidates, a limited number of bridge entities are retained.
Specifically, up to three newly identified bridge entities are selected at each
round, with duplicates removed. Let $B^{(r)}$ denote the retained candidates.
The entity set is updated as
\[
E^{(r)}=E^{(r-1)}\cup B^{(r)}.
\]
Consequently, entities that are not explicitly present in the original query
can become retrieval signals in subsequent rounds, enabling progressive
discovery of intermediate evidence.

\begin{figure*}[t!]
  \centering
  \includegraphics[width=\linewidth]{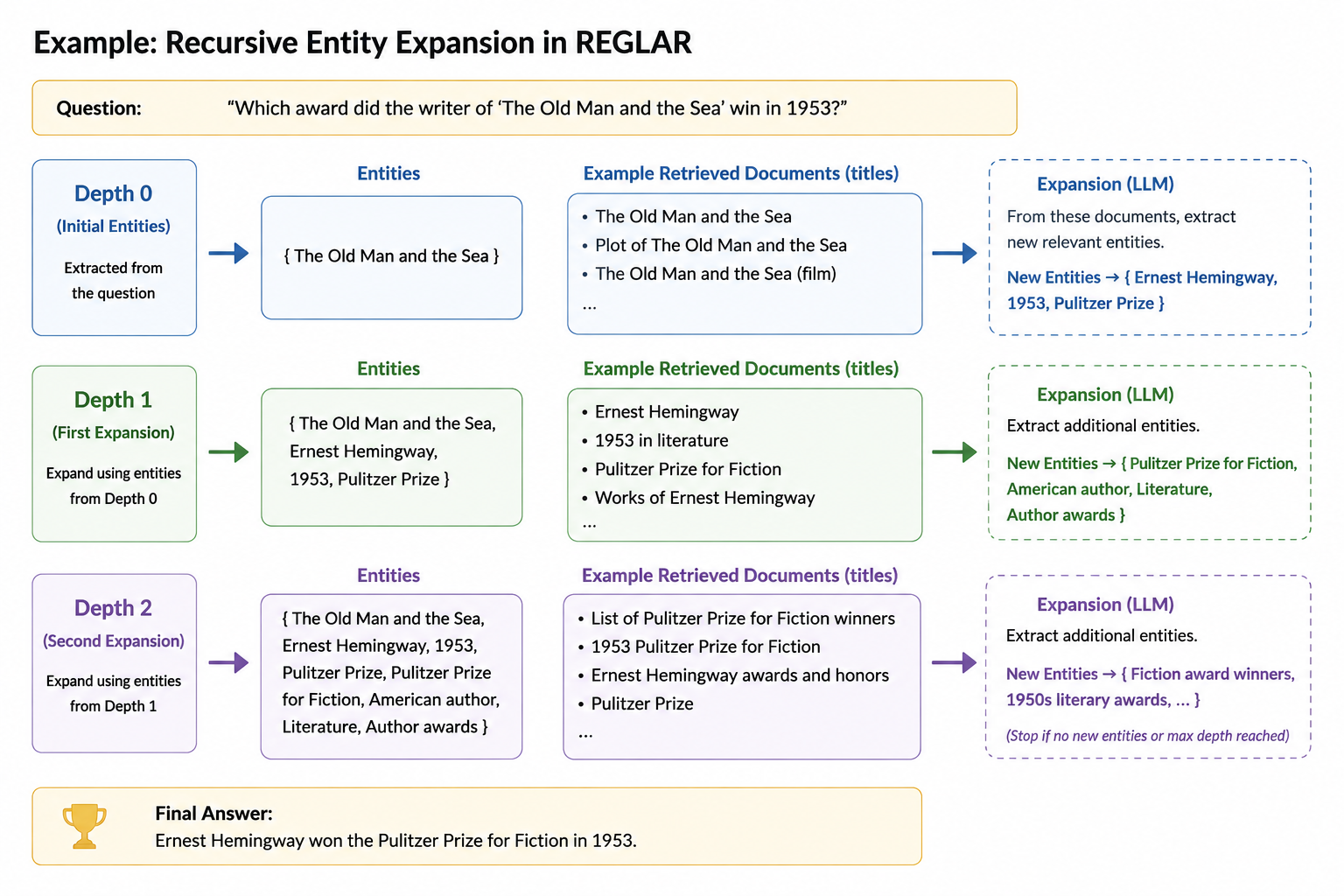}
  \caption{Example of recursive entity expansion in REGLAR. Entities extracted
from retrieved evidence are iteratively used to guide subsequent retrieval steps, enabling the discovery of additional evidence for multi-hop question answering.}
  \Description{Worked example of recursive entity expansion over several rounds, each round adding bridge entities found in the retrieved evidence.}
  \label{fig:recursive-example}
\end{figure*}

\subsection{Recursion Depth}

We evaluate recursive retrieval at fixed depths to measure the contribution of
additional expansion rounds. For a fixed depth $d$,
\[
E^{*}=E^{(d)}.
\]
Experiments consider $d\in\{1,2,3,4,5\}$. We additionally evaluate a convergent
variant, denoted as \textsc{REGLAR}$_{\mathrm{conv}}$, which continues expansion
until the entity set converges or a stopping condition is reached. The maximum
number of recursion rounds is 12:
\[
E^{(r)}=E^{(r-1)}
\quad\text{or}\quad
r=r_{\max},\qquad r_{\max}=12.
\]
Thus, the convergent variant avoids assuming that a larger fixed recursion depth
will necessarily produce better retrieval.

\subsection{Final Passage Retrieval}

After recursive expansion, the final entity set $E^{*}$ is used to retrieve
label-matched passages:
\[
\mathcal{C}_{\mathrm{label}}
=
R_{\mathrm{label}}(E^{*},\mathcal{C}).
\]
The retrieved passages are ranked by relevance and the top-$k$ passages are
selected:
\[
\mathcal{C}^{**}
=
\operatorname{TopK}(\mathcal{C}_{\mathrm{label}}).
\]
The resulting passages are provided to the LLM reader to generate the final
answer. The complete retrieval process can therefore be summarized as
\[
q
\rightarrow
E^{(0)}
\rightarrow
\mathcal{D}_{\mathrm{matched}}^{(0)}
\rightarrow
E^{(1)}
\rightarrow\cdots\rightarrow
E^{*}
\rightarrow
\mathcal{C}^{**}
\rightarrow r.
\]

\begin{table*}[t]
\centering
\normalsize
\setlength{\tabcolsep}{9pt}
\begin{tabular}{lcccccc}
\toprule
\textbf{Method} &
\multicolumn{2}{c}{\textbf{2Wiki}} &
\multicolumn{2}{c}{\textbf{HotpotQA}} &
\multicolumn{2}{c}{\textbf{MuSiQue}} \\
\cmidrule(lr){2-3}\cmidrule(lr){4-5}\cmidrule(lr){6-7}
& EM & F1 & EM & F1 & EM & F1 \\
\midrule
BM25 & 30.8 & 33.1 & 42.6 & 55.1 & 12.4 & 21.7 \\
BM25+Rerank & 36.4 & 38.5 & 49.2 & 60.5 & 15.6 & 26.1 \\
DenseRAG & 40.6 & 43.9 & 45.2 & 57.4 & 20.8 & 30.5 \\
Vanilla RAG & 34.2 & 36.8 & 41.2 & 53.7 & 20.4 & 29.2 \\
IRCoT & 41.2 & 46.8 & 48.0 & 64.2 & 26.6 & \textbf{39.9} \\
WebRAG & 65.4 & 71.5 & \textbf{54.8} & \textbf{69.4} & \textbf{28.2} & 38.5 \\
\midrule
Labeled RAG ($d=0$) & 48.0 & 50.3 & 40.6 & 53.6 & 18.8 & 28.0 \\
Recursive LRAG ($d=1$) & 69.4 & 74.9 & 47.2 & 62.1 & 24.4 & 33.5 \\
\textsc{REGLAR}$_{\mathrm{conv}}$ & \textbf{72.6} & \textbf{78.5}
& 49.2 & 63.6 & 27.0 & 35.9 \\
\bottomrule
\end{tabular}
\caption{Answer quality (\%) on the three multi-hop QA benchmarks using
GPT-4.1-mini (500 questions per dataset). Single-shot baselines use $k=10$;
WebRAG is the hybrid variant. Bold marks the best score in each column.}
\label{tab:comparison}
\end{table*}

\begin{table*}[t]
\centering
\normalsize
\setlength{\tabcolsep}{5pt}
\begin{tabular}{lcccccccc}
\toprule
& \multicolumn{2}{c}{\textbf{2Wiki}} & \multicolumn{2}{c}{\textbf{HotpotQA}}
& \multicolumn{2}{c}{\textbf{MuSiQue}} & & \\
\cmidrule(lr){2-3}\cmidrule(lr){4-5}\cmidrule(lr){6-7}
\textbf{Depth} & EM & F1 & EM & F1 & EM & F1 & \textbf{Tokens/q} & \textbf{LLM Calls} \\
\midrule
$d=0$ (Labeled RAG) & 48.0 & 50.3 & 40.6 & 53.6 & 18.8 & 28.0 & 1260 & 2.00 \\
$d=1$ & 69.4 & 74.9 & 47.2 & 62.1 & 24.4 & 33.5 & 2127 & 3.00 \\
$d=2$ & 69.2 & 75.2 & 48.6 & 62.1 & 26.0 & 35.4 & 2956 & 3.77 \\
$d=3$ & 70.2 & 76.4 & 48.2 & 61.5 & 26.0 & 34.7 & 3346 & 4.09 \\
$d=4$ & 70.0 & 75.6 & 48.0 & 62.3 & 27.0 & 36.2 & 3428 & 4.16 \\
$d=5$ & 69.2 & 75.3 & 48.6 & 63.2 & 25.8 & 35.0 & 3535 & 4.20 \\
\textsc{REGLAR}$_{\mathrm{conv}}$ & 72.6 & 78.5 & 49.2 & 63.6 & 27.0 & 35.9 & 3623 & 4.24 \\
\bottomrule
\end{tabular}
\caption{Effect of recursion depth with GPT-4.1-mini. EM and F1 in \%; Tokens/q
and LLM Calls are averaged across the three datasets.}
\label{tab:depth}
\end{table*}

\subsection{Experimental Setup}

We evaluate \textsc{REGLAR} on three multi-hop question answering benchmarks
built from Wikipedia. 2WikiMultiHopQA~\cite{ho-etal-2020-constructing} tests
reasoning over multiple articles through four question types (comparison,
inference, compositional, and bridge-comparison). HotpotQA~\cite{yang2018hotpotqa}
contains bridge questions, which require an intermediate entity, and comparison
questions. MuSiQue~\cite{trivedi2022musique} composes connected single-hop
questions into two- to four-hop questions designed to reduce reasoning
shortcuts, which makes it the most demanding of the three. We compare against lexical retrieval
(BM25), BM25 with cross-encoder reranking\footnote{\url{https://huggingface.co/cross-encoder/ms-marco-MiniLM-L-6-v2}},
dense retrieval (DenseRAG, using the same embedding model as \textsc{REGLAR}),
standard passage-level RAG over the same ChromaDB index (Vanilla RAG), the
iterative retrieve-and-reason method IRCoT~\cite{trivedi-etal-2023-interleaving},
and the hyperlink-based WebRAG~\cite{mazaheri2025enhancing} (hybrid variant). All
single-shot baselines retrieve $k=10$ documents. The main benchmark evaluates
the same 500 questions per dataset (sampled with seed 42) with GPT-4.1-mini,
providing a consistent setting for comparing the evaluated retrieval
configurations.

Documents are indexed in ChromaDB\footnote{\url{https://www.trychroma.com/}}
using 256-token passages with a 25-word overlap. \textsc{REGLAR} uses
$k_{\min}=5$ as the fallback retrieval budget and $k_{\max}=15$ as the upper
bound for retrieved label-matched chunks, with
\texttt{all-mpnet-base-v2}\footnote{\url{https://huggingface.co/sentence-transformers/all-mpnet-base-v2}}
for passage embeddings. Entity extraction and answer generation are performed
with GPT-4.1-mini\footnote{\url{https://openai.com/index/gpt-4-1/}} accessed
through the OpenRouter API\footnote{\url{https://openrouter.ai/}}, with
temperature~0 and a maximum of 512 output tokens. Embedding and index
construction were run on a single NVIDIA A100 (80\,GB) GPU; all LLM calls were
made through the API. To examine whether the effect of recursive entity
expansion depends on the reader model, we additionally evaluate Labeled RAG and
\textsc{REGLAR}$_{\mathrm{conv}}$ with Qwen3-8B as the reader. On
2WikiMultiHopQA this is a full end-to-end run; on HotpotQA and MuSiQue the
retrieved contexts (and the GPT-4.1-mini entity extraction that produced them)
are reused and only the reader is replaced. The framework is evaluated using
fixed recursion depths $d\in\{1,\ldots,5\}$ and a convergent variant with a
maximum of 12 recursion rounds.

We report Exact Match (EM) and token-level F1, computed after lower-casing and
removing punctuation and redundant whitespace, and taking the maximum over the
gold answer and its aliases. To assess retrieval and efficiency, we also report
supporting-document recall (the fraction of gold supporting documents present in
the retrieved context), tokens per query, and LLM calls per query. Differences
between methods are tested with a two-sided paired bootstrap over questions
(10{,}000 resamples).

\section{Evaluation}
\label{sec:evaluation}

\subsection{Main Results}

Table~\ref{tab:comparison} compares \textsc{REGLAR} with representative lexical,
dense, iterative, and graph-based retrieval methods under the main 500-question
seed-42 evaluation setting using GPT-4.1-mini. The results show that recursive
label-driven retrieval provides substantial gains over non-recursive label-based
retrieval, although the magnitude of improvement varies across datasets.

On 2WikiMultiHopQA, \textsc{REGLAR}$_{\mathrm{conv}}$ achieves 72.60\% EM and
78.50\% F1, compared with 48.00\% EM and 50.30\% F1 for Labeled RAG and
34.20\% EM and 36.80\% F1 for Vanilla RAG. It also exceeds WebRAG, which
achieves 65.40\% EM and 71.50\% F1. On HotpotQA, \textsc{REGLAR}$_{\mathrm{conv}}$
achieves 49.20\% EM and 63.60\% F1, improving over Labeled RAG
(40.60\%/53.60\%) but remaining below WebRAG (54.80\%/69.40\%) and slightly
below IRCoT in F1 (64.20\%). On MuSiQue, \textsc{REGLAR}$_{\mathrm{conv}}$
reaches 27.00\% EM and 35.90\% F1, improving over Labeled RAG
(18.80\%/28.00\%). WebRAG remains higher on this dataset with 28.20\% EM and
38.50\% F1, and IRCoT reaches the highest F1 (39.90\%). Across the three datasets,
\textsc{REGLAR}$_{\mathrm{conv}}$ obtains an average of 49.60\% EM and
59.33\% F1, comparable to WebRAG (49.47\% EM and 59.80\% F1) and well above
IRCoT (38.60\% EM and 50.30\% F1). The comparison with WebRAG is informative:
WebRAG follows the explicit hyperlink structure of the corpus, whereas
\textsc{REGLAR} needs only an index of document labels and discovers connections
from entities in retrieved text. In paired bootstrap tests on EM, the gains of
\textsc{REGLAR}$_{\mathrm{conv}}$ over Labeled RAG are significant on all three
datasets ($p<0.001$), as is its advantage over WebRAG on 2WikiMultiHopQA
($+7.2$ points, $p<0.001$). WebRAG is significantly better on HotpotQA
($-5.6$ points, $p=0.007$), while the differences from WebRAG on MuSiQue and
from IRCoT on HotpotQA and MuSiQue are not significant ($p>0.6$).

\begin{figure}[t!]
  \centering
  \includegraphics[width=\linewidth]{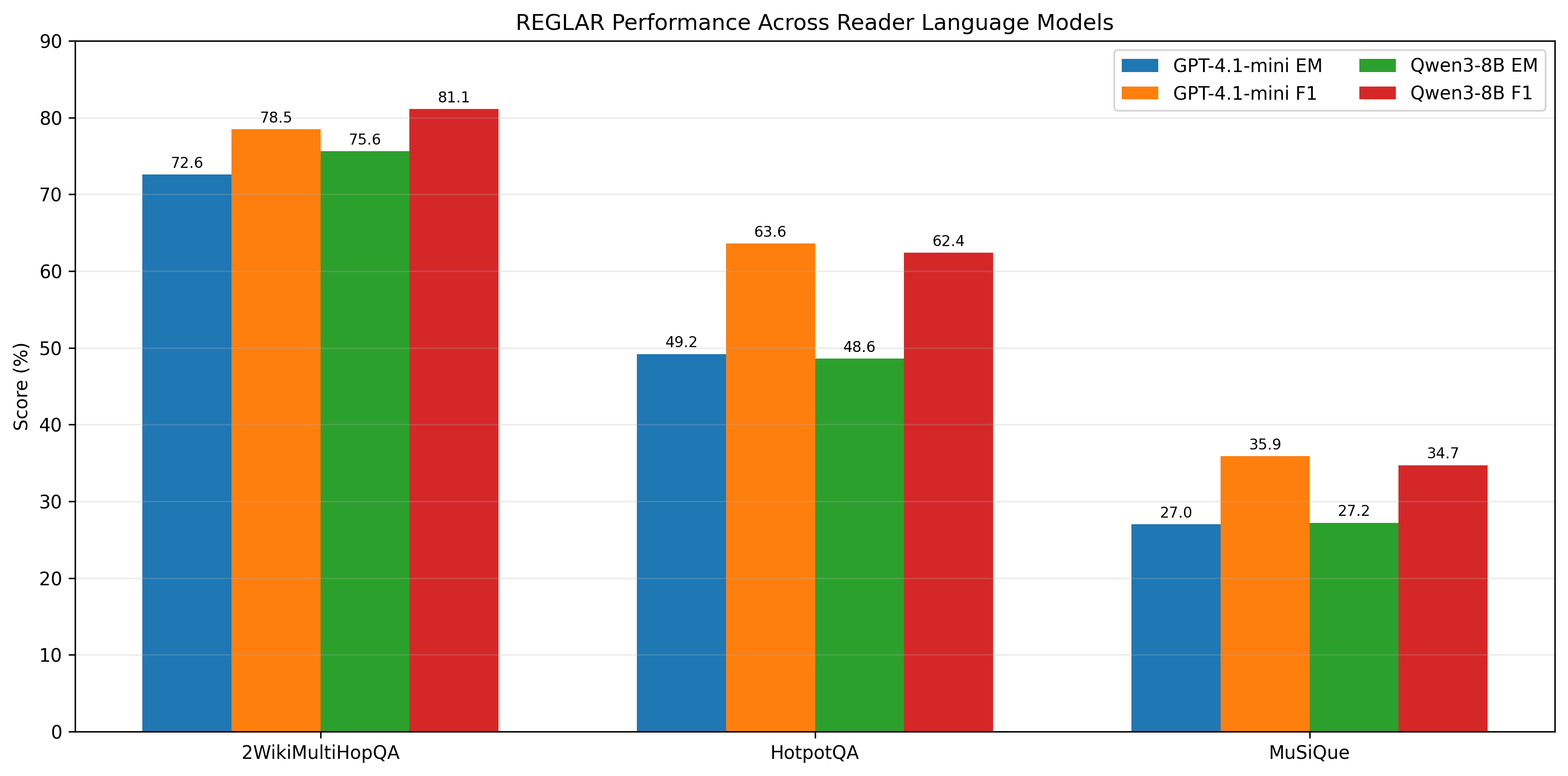}
  \caption{\textsc{REGLAR}$_{\mathrm{conv}}$ answer quality with GPT-4.1-mini and
  Qwen3-8B as the reader. For HotpotQA and MuSiQue the Qwen3-8B reader is applied
  to the contexts retrieved in the GPT-4.1-mini run.}
  \Description{Grouped bar chart of EM and F1 for GPT-4.1-mini and Qwen3-8B readers on 2WikiMultiHopQA, HotpotQA and MuSiQue.}
  \label{fig:average_performance_per_LLM}
\end{figure}

\subsection{Ablation and Retrieval Analysis}

We next examine the effect of recursive expansion. Labeled RAG corresponds to
$d=0$, while Recursive LRAG is evaluated at depths $d\in\{1,\ldots,5\}$. The
largest improvement occurs at the first recursive step. On 2WikiMultiHopQA,
EM and F1 increase from 48.00\%/50.30\% at $d=0$ to 69.40\%/74.90\% at
$d=1$. The corresponding improvements are from 40.60\%/53.60\% to
47.20\%/62.10\% on HotpotQA and from 18.80\%/28.00\% to
24.40\%/33.50\% on MuSiQue. In contrast, increasing the fixed depth beyond
$d=1$ produces relatively small and non-monotonic changes
(Table~\ref{tab:depth}). The convergent variant provides an alternative to
selecting a fixed depth and achieves 72.60\%/78.50\%, 49.20\%/63.60\%, and
27.00\%/35.90\% on the three datasets, respectively.

The retrieval results support this behavior. \textsc{REGLAR}$_{\mathrm{conv}}$
recovers 98.6\%, 73.9\%, and 57.7\% of gold supporting documents on
2WikiMultiHopQA, HotpotQA, and MuSiQue, respectively, compared with
67.2\%, 64.1\%, and 51.6\% for Labeled RAG. Thus, recursive entity expansion
substantially increases evidence coverage, particularly on 2WikiMultiHopQA,
where nearly every supporting document is reached. The smaller increases on
HotpotQA and MuSiQue suggest that some supporting documents are not reachable
through the extracted entities, either because the connecting entity is not
extracted or because it does not match a document label. \textsc{REGLAR} is
lightweight to deploy: it needs no offline graph construction, no corpus-wide
entity recognition, and no training, and its only index beyond the passage
vector store is the set of document labels. Entity extraction is called once
on the query and once per expansion round, and one further call generates the
answer, so $d=0$ uses two LLM calls and $d=1$ uses three.
However, greater recursion also increases inference cost: average token usage
rises from 2,127 tokens per query at $d=1$ to 3,535 at $d=5$, while average
LLM calls increase from 3.00 to approximately 4.20. The convergent variant uses
approximately 3,623 tokens and 4.24 calls per query. These results indicate
that the primary benefit of recursion is obtained from the initial expansion,
while deeper expansion increases computational requirements without producing
proportional gains in answer quality (Table~\ref{tab:retrieval_efficiency}).

\begin{table}[t]
\centering
\small
\setlength{\tabcolsep}{3pt}
\begin{tabular}{lcccc}
\toprule
\textbf{Method}
& \textbf{Recall}
& \textbf{Tokens/q}
& \textbf{\$/1K q}
& \textbf{LLM Calls} \\
\midrule

Vanilla RAG ($k=10$)
    & 58.5 & 820  & 0.33 & 1.00 \\

Labeled RAG
    & 61.0 & 1260 & 0.52 & 2.00 \\

Recursive ($d=1$)
    & 76.2 & 2127 & 0.88 & 3.00 \\

Recursive ($d=5$)
    & 76.7 & 3535 & 1.47 & 4.20 \\

\textsc{REGLAR}$_{\mathrm{conv}}$
    & 76.7 & 3623 & 1.51 & 4.24 \\

WebRAG (hybrid)
    & 83.2 & 2492 & 1.00 & 1.00 \\

\bottomrule
\end{tabular}
\caption{Average retrieval quality and operational cost across 2WikiMultiHopQA,
HotpotQA, and MuSiQue using GPT-4.1-mini. Recall is the average percentage
of gold supporting documents recovered in the retrieved context. Tokens/q,
estimated cost per 1,000 queries, and LLM Calls are averaged across the three
datasets.}
\label{tab:retrieval_efficiency}
\end{table}

With Qwen3-8B as the reader, recursive expansion yields the same qualitative
improvement: moving from Labeled RAG to the convergent variant raises EM
from 46.2\% to 75.6\% on 2WikiMultiHopQA, from 40.8\% to 48.6\% on HotpotQA, and
from 20.2\% to 27.2\% on MuSiQue (Figure~\ref{fig:average_performance_per_LLM}).
This suggests that the effect is not restricted to the main GPT-4.1-mini reader
configuration.

\begin{figure*}[t!]
  \centering
  \includegraphics[width=\linewidth]{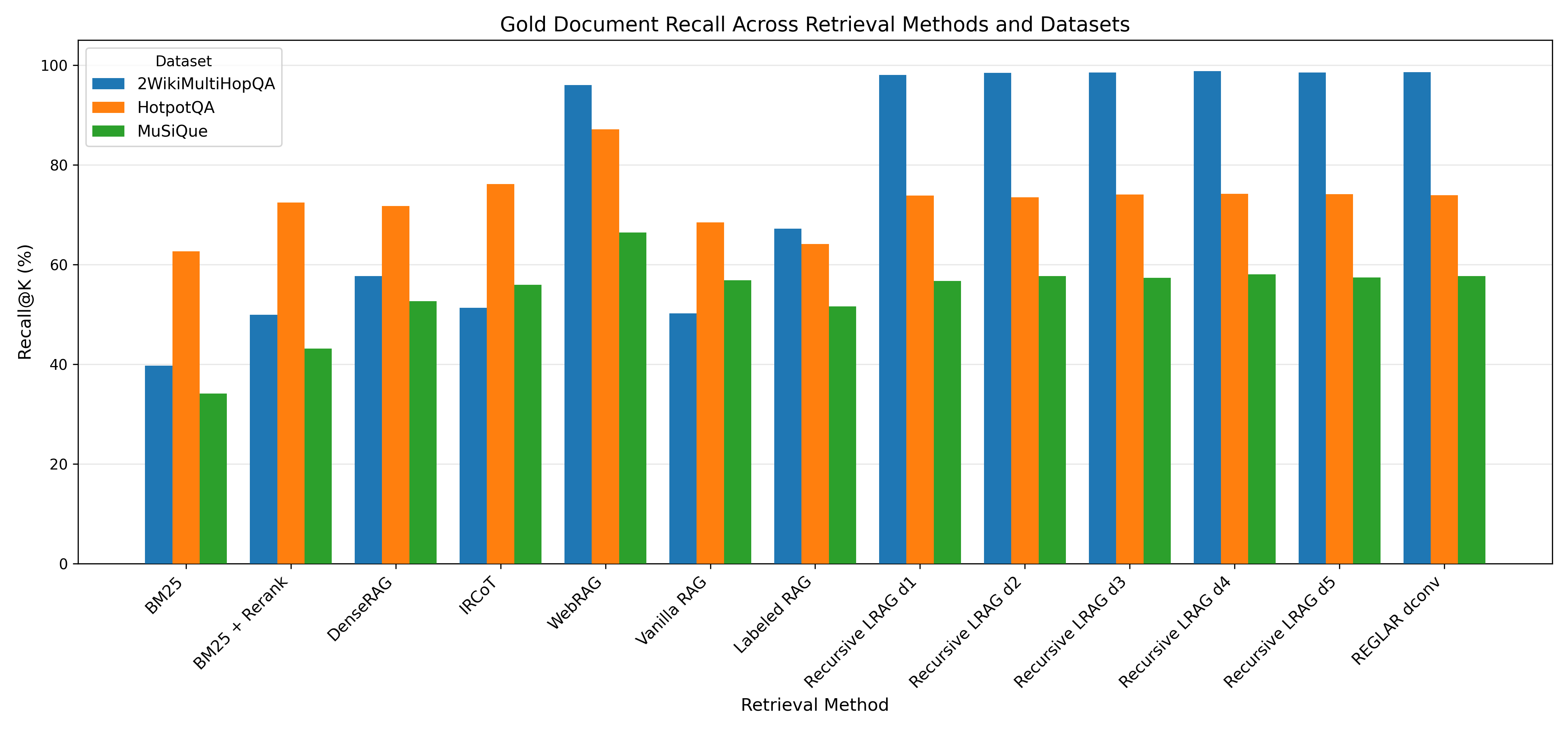}
  \caption{Gold supporting-document recall of the retrieved context across
  methods and datasets (GPT-4.1-mini runs; single-shot baselines with $k=10$,
  WebRAG hybrid).}
  \Description{Grouped bar chart of gold document recall per method for 2WikiMultiHopQA, HotpotQA and MuSiQue.}
  \label{fig:average_k_by_approach_per_dataset}
\end{figure*}

\section{Conclusion and Future Work}

We presented \textsc{REGLAR}, a training-free retrieval framework for multi-hop
question answering that progressively expands the retrieval space using entities
discovered from previously retrieved evidence. Starting from entities extracted
from the query, \textsc{REGLAR} retrieves label-matched documents, extracts new
bridge entities, and iteratively uses them as retrieval signals for subsequent
rounds. This enables the system to uncover intermediate evidence that is not
explicitly represented in the original query without requiring an explicit
document graph.

Experiments on 2WikiMultiHopQA, HotpotQA, and MuSiQue show that recursive
entity expansion consistently improves over non-recursive Labeled RAG, with the
largest gains occurring at the first recursive step. The convergent configuration
achieves 72.60\% EM and 78.50\% F1 on 2WikiMultiHopQA, 49.20\% EM and
63.60\% F1 on HotpotQA, and 27.00\% EM and 35.90\% F1 on MuSiQue. However,
deeper fixed-depth expansion produces relatively small and non-monotonic
changes while increasing computational cost. These findings indicate that the
benefit of recursion comes primarily from discovering useful intermediate
entities rather than simply increasing retrieval depth.

Current limitations include dependence on accurate entity extraction and
entity-to-label matching: entities that do not correspond to a document label,
and connecting entities that are missed, leave supporting documents unreachable.
Errors can also propagate across rounds, and each round adds inference cost
when an LLM extractor is used. Future work will evaluate conventional entity
recognizers and entity linkers as cheaper substitutes for the LLM, combine
label-driven expansion with explicit hyperlinks when they are available, and
investigate relevance-aware filtering of recursively discovered evidence and
adaptive stopping criteria. Evaluation on larger and more diverse
real-world document collections is also needed to assess the generality of the
approach.

\bibliographystyle{ACM-Reference-Format}
\bibliography{references}

\end{document}